\documentclass[letterpaper]{article} 
\usepackage{aaai2027} 
\usepackage[hyphens]{url}  
\usepackage{graphicx} 
\usepackage{natbib}  
\usepackage{caption} 
\usepackage{amsfonts}
\usepackage{amsmath}
\usepackage{amssymb}
\usepackage{algorithm}
\usepackage{algorithmic}

\usepackage{newfloat}
\usepackage{listings}
\DeclareCaptionStyle{ruled}{labelfont=normalfont,labelsep=colon,strut=off} 
\floatstyle{ruled}
\newfloat{listing}{tb}{lst}{}
\floatname{listing}{Listing}
\usepackage{multirow}
\usepackage{makecell}
\usepackage{booktabs}
\usepackage{tabularx}
\usepackage{fvextra}
\usepackage{tcolorbox}
\tcbuselibrary{skins,breakable,listings}
\usepackage{xspace}

\newcommand{\sys}{\texttt{TRIAL}\xspace}

\newcommand{\qwenxxs}{Qwen3.5-0.8B}
\newcommand{\qwenxs}{Qwen3.5-4B}
\newcommand{\qwens}{Qwen3.5-9B}
\newcommand{\qwenm}{Qwen3.5-27B}

\newcommand{\qwenl}{Qwen3.5-35B-A3B}
\newcommand{\qwenxl}{Qwen3.5-122B-A10B}
\newcommand{\gpt}{gpt-oss-120b}
\newcommand{\minimax}{MiniMax-M2.7}
\newcommand{\glm}{GLM-5.2}
\newcommand{\deepseekflash}{DeepSeek-V4-Flash}
\newcommand{\deepseek}{DeepSeek-V4-Pro}
\newcommand{\qwenagent}{Qwen-AgentWorld-35B-A3B}

\definecolor{softgray}{HTML}{F5F5F7}

\title{Training LLM Agents to Recover from Tool-Response Interruptions}

\author{
    Sirui Chen\textsuperscript{\rm 1,\rm 2,\rm 3},
    Yutian Chen\textsuperscript{\rm 1},
    Yuting Luo\textsuperscript{\rm 1},\\
    Yu Wang\textsuperscript{\rm 1},
    Beier Zhu\textsuperscript{\rm 4}\corresponding,
    Hanwang Zhang\textsuperscript{\rm 3},
    Shengjie Zhao\textsuperscript{\rm 1}\corresponding,
    Chaochao Lu\textsuperscript{\rm 2}\corresponding
}
\affiliations{
    \textsuperscript{\rm 1}Tongji University\\
    \textsuperscript{\rm 2}Shanghai Artificial Intelligence Laboratory\\
    \textsuperscript{\rm 3}Nanyang Technological University\\
    \textsuperscript{\rm 4}University of Science and Technology of China\\
    2111292@tongji.edu.cn, beier.zhu@ustc.edu.cn, shengjiezhao@tongji.edu.cn, luchaochao@pjlab.org.cn
}

\begin{document}

\maketitle

\begin{abstract}
Recent advances in large language models (LLMs) have substantially improved agents' ability to solve complex tasks through tool using.
However, even an otherwise valid tool-use trajectory can be interrupted by a timeout, malformed response, or inconsistent content.
Existing tool-use training methods primarily improve general tool-use capabilities under reliable responses, leaving recovery from such interruptions underexplored.
To address this gap, we introduce an operational taxonomy of tool-response interruptions comprising runtime execution, response integrity, and content consistency.
Building on this taxonomy, we propose \textbf{\sys}, an interruption-aware reinforcement learning (RL) framework that jointly learns recovery from controlled tool-response interruptions and tool use from clean trajectories. 
Experiments across three model scales on five benchmarks spanning general tool use and recovery from tool-side perturbations show that \sys achieves higher average performance than the corresponding base and GRPO baselines.
In the recovery-focused evaluation, \sys also recovers more often from perturbations and incurs lower additional interaction costs than both baselines.
Across seven out-of-domain benchmarks, the \sys-trained models also retain general-task performance.
\end{abstract}
\section{Introduction}
\label{sec:introduction}

Tool use extends the capabilities of LLM agents beyond content generation, enabling them to solve complex tasks by invoking external software and interacting with executable environments \citep{NEURIPS2023_d842425e,wolflein-etal-2025-llm,sullivan-etal-2025-procedural}.
This capability, however, also couples the agent policy to its environment: intermediate tool responses become part of the interaction history and shape subsequent reasoning and actions, particularly in stateful and multi-turn settings \citep{lu-etal-2025-toolsandbox}.
Consequently, reliable tool use requires not only selecting an appropriate tool and arguments, but also using the resulting tool response to determine subsequent actions.
Recent tool-use training methods optimize task success through reinforcement learning or procedurally generated environments \citep{zeng-etal-2025-tool,sullivan-etal-2025-procedural}, while recovery from tool-response interruptions remains relatively underexplored.
In real-world environments, even valid tool calls can encounter tool-response interruptions.
These interruptions include timeouts, rate limits, and server errors, as well as malformed, incomplete, or semantically inconsistent responses \citep{zhou2026simulation,wang2026agentnoisebench,zhu2026tools}.
Training only with reliable responses therefore provides little direct recovery experience, leaving otherwise capable agents brittle when such interruptions occur.

To address this gap, we first organize these tool-response interruptions into an operational taxonomy of three categories:
(1) \emph{runtime execution} covers calls that do not complete successfully; (2) \emph{response integrity} covers responses that violate the expected syntax, fields, or completeness; and (3) \emph{content consistency} covers structurally valid responses with contextually or internally inconsistent content.
Building on this taxonomy, we introduce \textbf{\sys} (\textbf{T}ool-Use \textbf{R}ecovery via \textbf{I}nterruption-\textbf{A}ware \textbf{L}earning), an interruption-aware RL framework that jointly learns recovery from controlled tool-response interruptions and tool use from clean trajectories.
\sys realizes this objective through controlled recovery rollout construction and joint clean--recovery policy optimization.
First, controlled recovery rollout construction starts from a successful trajectory collected without interruption, which we call a clean trajectory.
It selects an eligible interruption subtype--step pair and replaces the target response according to that subtype.
The agent then resumes rollout from the resulting interrupted history to produce multiple recovery continuations.
Second, joint policy optimization compares these recovery continuations using the task reward and applies recovery learning only to outputs generated after the interruption.
It also includes clean trajectories in the same GRPO update~\citep{shao2024deepseekmath}, retaining the training signal for tool use without injected interruptions. Together, these components improve recovery from tool-response interruptions while preserving general tool-use performance.

We evaluate \sys at three model scales on five in-domain benchmarks spanning general tool use and recovery from tool-side perturbations.
At every scale, \sys achieves higher average performance than the corresponding base and GRPO baselines.
In the recovery-focused evaluation, it also achieves a higher perturbation recovery rate and lower recovery cost than either baseline.
Beyond the in-domain setting, the 4B and 9B \sys models also retain general-task performance across seven out-of-domain benchmarks.

Our main contributions are summarized as follows:
\begin{itemize}
    \item We formalize recovery from a transient tool-response interruption following a valid tool call and introduce an operational taxonomy of three categories of runtime execution, response integrity, and content consistency.
    \item We introduce \sys, an RL framework that learns recovery behavior from controlled tool-response interruptions while preserving general tool-use performance.
    \item We conduct comprehensive experiments to validate the effectiveness of \sys. Results show that \sys outperforms base and GRPO in average tool-use performance, recovery effectiveness, and recovery efficiency, while retaining general-task performance.
\end{itemize}
\section{Related Work}
\label{sec:related_work}

\noindent \textbf{Tool-use agents.}
LLM agents acquire tool-use capabilities through supervised post-training and interactive optimization.
Supervised methods construct large-scale agent trajectories or verifiable function-calling data to learn tool retrieval, selection, argument generation, and multi-step interaction \citep{qin2024toolllm,zeng-etal-2024-agenttuning,liu2024apigen,liu2025toolace,wang2025toolgen}.
Beyond imitation of fixed demonstrations, trajectory-optimization methods exploit policy-generated successes and failures or step-level feedback to refine agent decisions \citep{song-etal-2024-trial,xiong-etal-2024-watch}.
More recent studies adopt reinforcement learning with task or execution feedback, using online curricula, tool-specific rewards, or finer-grained credit assignment to improve long-horizon behavior and tool-use generalization \citep{qi2025webrl,feng2025gigpo,zeng-etal-2025-tool}.
Despite their different training objectives, these methods primarily optimize task-oriented tool use when valid calls yield usable feedback, leaving recovery from environment-side response failures outside their main scope.

\noindent \textbf{Tool failures and agent recovery.}
Recent work examines failure conditions beyond nominal tool execution.
\textsc{Tools Fail} studies the detection of silent errors in faulty tools, while \textsc{FAIL-TaLMs} evaluates underspecified requests and unavailable tools \citep{sun-etal-2024-tools,trevino-etal-2025-benchmarking}.
Recent benchmarks broaden this scope to noisy tool interactions, gaps between simulation and deployment, and dynamic anomalies that require replanning \citep{wang2026agentnoisebench,zhou2026simulation,zhu2026tools}.
Beyond evaluation, \textsc{PALADIN} combines recovery-annotated trajectories with inference-time retrieval of failure cases, whereas Fission-GRPO converts on-policy execution errors into corrective supervision through diagnostic feedback and recovery resampling \citep{vuddanti2025paladin,zhang-etal-2026-robust}.
Our setting complements these studies by controlling the interruption point, comparing continuations from the same interrupted history, and jointly training them with clean trajectories using post-interruption credit assignment.
\section{Method}
\label{sec:method}
\begin{table}[t]
    \centering
    \small
    \setlength{\tabcolsep}{2.5pt}
    \renewcommand{\arraystretch}{1.08}
    \begin{tabularx}{\columnwidth}{
        @{}
        >{\centering\arraybackslash}p{0.07\columnwidth}
        >{\raggedright\arraybackslash}p{0.26\columnwidth}
        >{\raggedright\arraybackslash}X
        @{}
    }
        \toprule
        \textbf{ID} & \textbf{Subtype} &
        \textbf{Operational Definitions} \\
        \midrule
        \multicolumn{3}{@{}c@{}}{\itshape A. Runtime Execution} \\
        A1 & Timeout & The call exceeds its response deadline and returns no
        usable result. \\
        A2 & Rate Limit & The service rejects the call after reaching a
        request or capacity limit. \\
        A3 & Server Error & The call terminates with a server-side error. \\
        \midrule
        \multicolumn{3}{@{}c@{}}{\itshape B. Response Integrity} \\
        B1 & Malformed JSON & The response violates JSON syntax and cannot be
        parsed. \\
        B2 & Field Renaming & An expected field is renamed, violating the
        response schema. \\
        B3 & Field Omission & A task-relevant field is omitted from an
        otherwise parseable response. \\
        B4 & Response Truncation & A value or result list is shortened, leaving
        the response incomplete. \\
        \midrule
        \multicolumn{3}{@{}c@{}}{\itshape C. Content Consistency} \\
        C1 & Invocation Inconsistency & The response conflicts with the current tool invocation. \\
        C2 & Internal Inconsistency & The response contains mutually
        inconsistent fields or records. \\
        \bottomrule
    \end{tabularx}
    \caption{Taxonomy of tool-response interruptions.}
    \label{tab:interruption_taxonomy}
\end{table}

\begin{figure*}[t]
\centering
\includegraphics[width=.9\textwidth]{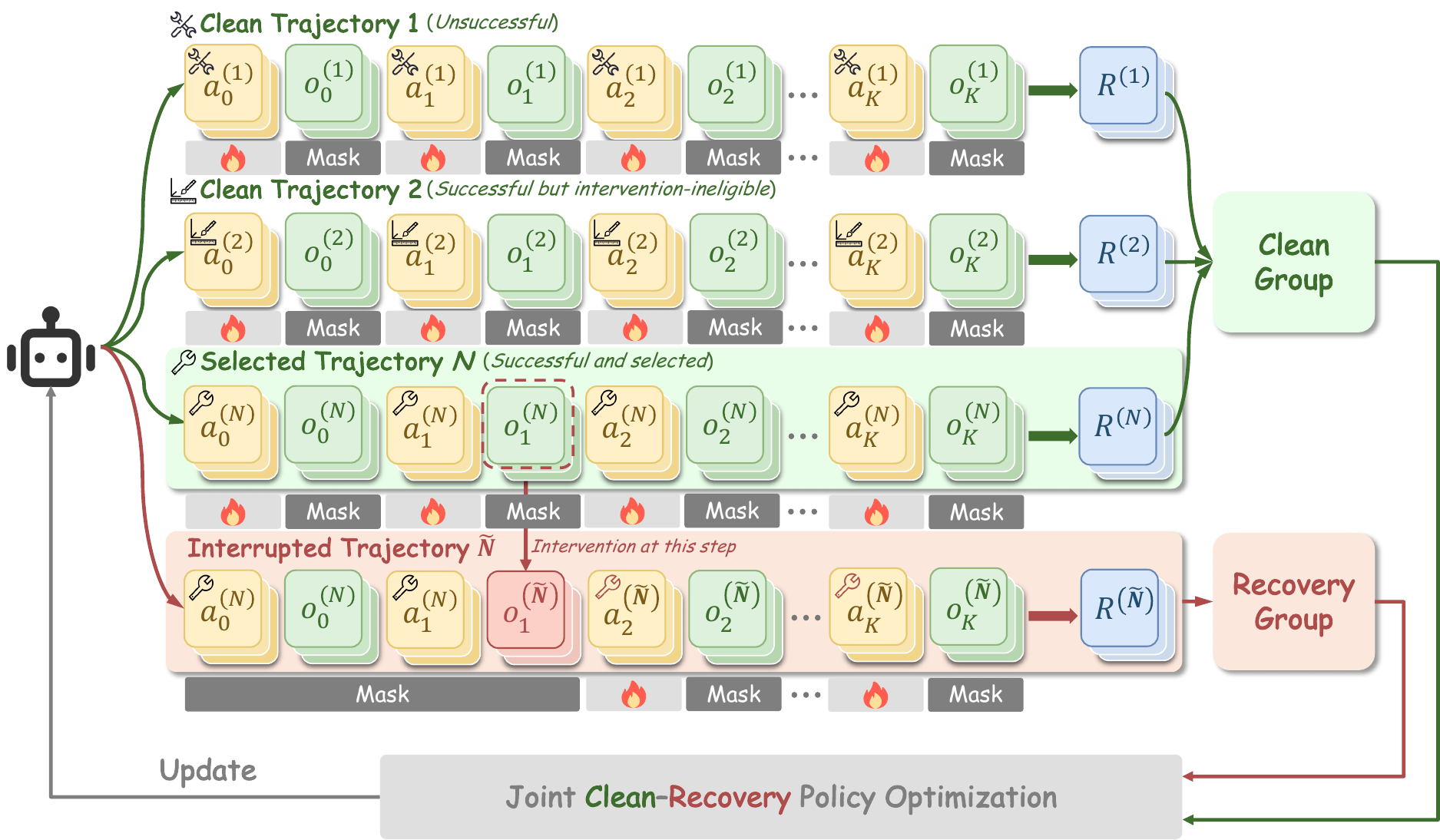}
\caption{Overview of \sys.
For each query, the rollout policy collects a clean group and selects a successful trajectory with an eligible interruption subtype--step pair.
Replacing the corresponding tool response produces a shared interrupted history from which multiple recovery suffixes are sampled.
Flame and gray-mask symbols denote positions included in and excluded from the loss, respectively: all policy outputs in clean trajectories are optimized, whereas only post-interruption outputs are optimized in recovery trajectories.
The clean and recovery groups are jointly optimized using GRPO.}
\label{fig:method_overview}
\end{figure*}

Figure~\ref{fig:method_overview} summarizes \sys.
From a group of clean trajectories, \sys selects a successful trajectory and an eligible interruption subtype--step pair.
It replaces the target tool response, samples recovery suffixes from the interrupted history, and jointly optimizes the clean and recovery groups.
We first formalize the interaction setting and interruption space (Sections~\ref{sec:problem_setup} and~\ref{sec:interruption_taxonomy}), then describe recovery-rollout construction (Section~\ref{sec:recovery_rollout_construction}) and joint optimization (Section~\ref{sec:policy_optimization}).

\subsection{Problem Setup}
\label{sec:problem_setup}

Given a task query \(q\) and its available tool schemas, let \(\pi_\theta\) be the agent policy, \(a_t\) its \(t\)-th tool call, and \(h_t\) the interaction history.
Let \(o_t\) denote the tool response after executing \(a_t\).
With \(\oplus\) denoting sequence concatenation, the interaction evolves as
\begin{equation}
    a_t \sim \pi_\theta(\cdot \mid h_t), \qquad
    h_{t+1}=h_t\oplus(a_t,o_t).
    \label{eq:clean_interaction}
\end{equation}
We denote a complete interaction between the policy and environment by \(\tau\).
We call \(\tau\) \emph{clean} if no interruption is injected and \emph{valid} if rollout collection and task evaluation complete and yield a task-level reward \(R(\tau)\).
A valid trajectory is \emph{successful} if \(R(\tau)\) satisfies the task evaluator's success criterion.
Thus, clean specifies how the trajectory is collected, valid whether collection and evaluation yield a reward, and successful whether it completes the task.

We denote the set of nine interruption subtypes listed in Table~\ref{tab:interruption_taxonomy} by \(\mathcal{C}\), and use \(c\in\mathcal{C}\) to index an individual subtype.
Given a clean trajectory \(\tau\), a subtype--step pair \((c,k)\) is eligible if tool step \(k\) satisfies the conditions for subtype \(c\) and \(\mathcal{I}_c(\tau,k)\) can construct the corresponding replacement response.
For an eligible pair, \(\mathcal{I}_c\) replaces \(o_k\) with \(\widetilde o_k=\mathcal{I}_c(\tau,k)\).
The resulting interrupted history is \(\widetilde h_{k+1}=h_k\oplus(a_k,\widetilde o_k)\), which differs from \(h_{k+1}\) only in the tool response at step \(k\).
We consider a single transient interruption per trajectory; subsequent tool calls proceed in the unmodified environment.

\subsection{Tool-Response Interruption Taxonomy}
\label{sec:interruption_taxonomy}

We apply controlled interruptions only to responses returned after valid tool calls; invalid calls and naturally occurring tool or backend failures are excluded.
Table~\ref{tab:interruption_taxonomy} presents nine subtypes, organized by whether the interruption prevents the tool call from completing successfully, violates the response contract, or preserves the response structure while corrupting its content \citep{sun-etal-2024-tools,zhou2026simulation,wang2026agentnoisebench,zhu2026tools}.

\subsection{Controlled Recovery Rollout Construction}
\label{sec:recovery_rollout_construction}

Given the taxonomy above, \sys constructs recovery rollouts in three stages.
First, \emph{success-gated intervention selection} collects a clean group and selects a successful trajectory with an eligible subtype--step pair.
Second, \emph{localized interrupted-history construction} replaces the selected tool response.
Third, \emph{shared-history recovery sampling} samples multiple suffixes from the resulting interrupted history.
Together, these stages condition recovery on a successful clean trajectory, localize the interruption to one tool response, and enable comparison from the same interrupted history.

\noindent\textbf{Success-gated intervention selection.}
At each training iteration, \(\pi_{\theta_{\mathrm{old}}}\) serves as the frozen rollout policy during data collection.
Let \(G_{\mathsf{cl}}\) and \(G_{\mathsf{rec}}\) denote the initial numbers of trajectories sampled per clean and recovery group, respectively.
For each query \(q\), \(\pi_{\theta_{\mathrm{old}}}\) interacts with \(\mathcal{E}\) to sample \(G_{\mathsf{cl}}\) complete clean trajectories, forming the clean group \(\mathcal{G}_q^{\mathsf{cl}}\).
A clean trajectory in \(\mathcal{G}_q^{\mathsf{cl}}\) is intervention-eligible only if it is successful, contains neither invalid tool calls nor naturally occurring tool or backend failures, and includes a nonterminal tool call with a parseable, nonempty response.
This success gate applies only to intervention selection; unsuccessful but valid clean trajectories remain in \(\mathcal{G}_q^{\mathsf{cl}}\) for policy optimization.
Among intervention-eligible trajectories, \sys first selects one trajectory and then one eligible subtype--step pair within it.
We rotate the subtype order across queries and training iterations, select the first eligible subtype, and deterministically choose an eligible step.
If the selected trajectory admits no eligible pair, the query contributes no recovery group.

\noindent\textbf{Localized interrupted-history construction.}
For the selected trajectory \(\tau\) and eligible subtype--step pair \((c,k)\), the intervention operator \(\mathcal{I}_c(\tau,k)\) changes only \(o_k\).
Runtime-execution interruptions replace the response with a synthetic timeout, rate-limit, or server-error message, whereas response-integrity interruptions deterministically alter its syntax, fields, or completeness.
To target fields likely to affect subsequent decisions, B2--B4 treat subsequent reuse of a response value in a later policy output---for example, as a tool-call argument---as a proxy for relevance.
Content-consistency interruptions preserve the response format while changing its values: C1 makes the response inconsistent with the tool invocation, whereas C2 introduces inconsistency among fields or records.

\noindent\textbf{Shared-history recovery sampling.}
The resulting interrupted history is
\[
    \widetilde h
    \equiv
    \widetilde h_{k+1}
    =
    h_k\oplus(a_k,\widetilde o_k).
\]
At this starting point, the clean and interrupted histories differ only in the target tool response.
This makes the failure location explicit while keeping the preceding interaction fixed.
Conditioned on \(\widetilde h\), \(\pi_{\theta_{\mathrm{old}}}\) samples suffixes \(u_i\).
Any subsequent tool calls in a suffix are executed by the unmodified environment \(\mathcal{E}\), without further injected interruptions.
The resulting groups are
\begin{equation}
    \mathcal{G}_q^{\mathsf{cl}}
    =
    \{\tau_i\}_{i=1}^{G_{\mathsf{cl}}},
    \qquad
    \mathcal{G}_{\widetilde h}^{\mathsf{rec}}
    =
    \{\widetilde h\oplus u_i\}_{i=1}^{G_{\mathsf{rec}}}.
    \label{eq:rollout_groups}
\end{equation}
Because all members of \(\mathcal{G}_{\widetilde h}^{\mathsf{rec}}\) share \(\widetilde h\), their within-group rewards compare the sampled suffixes \(u_i\).
Across a batch, all clean groups form the clean channel, whereas all constructed recovery groups form the recovery channel.

\subsection{Joint Clean-Recovery Policy Optimization}
\label{sec:policy_optimization}

Given the clean and recovery groups constructed above, \sys updates the policy using the GRPO objective~\citep{shao2024deepseekmath}.
Relative advantages are computed separately within each rollout group, following GRPO.
\sys modifies the update in two ways: recovery loss is applied only to sampled suffixes, and groups and channels receive equal policy-gradient weight.

\noindent\textbf{Token-level loss masking and group-relative advantage.}
For a clean trajectory \(\tau\) and a recovery trajectory \(\widetilde h\oplus u\), let \(\mathcal{T}(\cdot)\) denote the token positions included in the policy loss:
\[
    \begin{aligned}
        \mathcal{T}(\tau)
        &=
        \{\text{policy-output positions in }\tau\},\\
        \mathcal{T}(\widetilde h\oplus u)
        &=
        \{\text{policy-output positions after }\widetilde h\}.
    \end{aligned}
\]
Thus, for a recovery trajectory, the policy loss is applied only to policy outputs in \(u\), while \(\widetilde h\) serves only as its conditioning history.
For optimization, each sampled group is filtered to valid trajectories satisfying \(\mathcal{T}(\tau)\neq\varnothing\); we continue to denote the retained group by \(\mathcal{G}\).
For each nonempty retained group, \sys computes
\begin{equation}
    A_{\mathcal{G}}(\tau)
    =
    R(\tau)
    -
    \frac{1}{|\mathcal{G}|}
    \sum_{\tau'\in\mathcal{G}} R(\tau').
    \label{eq:group_advantage}
\end{equation}
Rewards are mean-centered separately within each clean or recovery group, without variance normalization, and \(A_{\mathcal{G}}(\tau)\) is applied only at positions in \(\mathcal{T}(\tau)\).
If all trajectories in \(\mathcal{G}\) receive the same reward, Eq.~\eqref{eq:group_advantage} gives \(A_{\mathcal{G}}(\tau)=0\) for every \(\tau\in\mathcal{G}\); such a group provides no policy-gradient signal and is excluded from the averages below.

\noindent\textbf{Equal group and channel weighting.}
A single token mean over the batch would weight each group, and hence each channel, in proportion to the number of optimized tokens it contributes.
Let \(\mathbb{G}_{\mathsf{cl}}\) and \(\mathbb{G}_{\mathsf{rec}}\) denote the clean and recovery groups retained after this exclusion, respectively.
The participating channels are \(\mathcal{Z}=\{z\in\{\mathsf{cl},\mathsf{rec}\}\mid \mathbb{G}_z\neq\varnothing\}\).
For each \(z\in\mathcal{Z}\) and \(\mathcal{G}\in\mathbb{G}_z\), let \(\overline{\ell}_{\mathcal{G}}(\theta)\) denote the mean GRPO policy-gradient loss over its optimized token positions, using \(A_{\mathcal{G}}(\tau)\).
The resulting policy-gradient term is
\begin{equation}
    \mathcal{L}_{\mathrm{pg}}(\theta)
    =
    \frac{1}{|\mathcal{Z}|}
    \sum_{z\in\mathcal{Z}}
    \frac{1}{|\mathbb{G}_z|}
    \sum_{\mathcal{G}\in\mathbb{G}_z}
    \overline{\ell}_{\mathcal{G}}(\theta).
    \label{eq:group_channel_weighting}
\end{equation}
This gives equal policy-gradient weight to the groups within each channel and to the channels in \(\mathcal{Z}\).
The underlying GRPO token loss and KL regularizer are otherwise unchanged.

Algorithm~\ref{alg:trial} summarizes one training iteration.
If recovery collection yields no valid trajectory, the policy update is skipped for that iteration.

\begin{algorithm}[h]
\caption{One \sys training iteration}
\label{alg:trial}
\begin{algorithmic}[1]
\REQUIRE A batch of queries $\mathcal{Q}$ with tool specifications; environment
$\mathcal{E}$; intervention operators
$\{\mathcal{I}_c\}_{c\in\mathcal{C}}$
\REQUIRE Frozen rollout policy $\pi_{\theta_{\mathrm{old}}}$; task evaluator
returning $R(\tau)$; group sizes
$G_{\mathsf{cl}},G_{\mathsf{rec}}$, both at least two
\ENSURE Updated policy $\pi_\theta$, or unchanged policy $\pi_{\theta_{\mathrm{old}}}$
\STATE Initialize $\theta\leftarrow\theta_{\mathrm{old}}$ and keep
$\pi_{\theta_{\mathrm{old}}}$ fixed during rollout collection
\FOR{each query $q\in\mathcal{Q}$}
    \STATE Collect and evaluate $\mathcal{G}_q^{\mathsf{cl}}$ with
    $\pi_{\theta_{\mathrm{old}}}$ interacting with $\mathcal{E}$
\ENDFOR
\FOR{each query $q\in\mathcal{Q}$}
    \STATE Attempt to select an intervention-eligible clean trajectory
    $\tau\in\mathcal{G}_q^{\mathsf{cl}}$ and an eligible subtype--step pair
    $(c,k)$, then construct $\widetilde h$
    \IF{interrupted-history construction and verification succeed}
        \STATE Collect and evaluate
        $\mathcal{G}_{\widetilde h}^{\mathsf{rec}}$ from the shared interrupted history
        $\widetilde h$ under $\pi_{\theta_{\mathrm{old}}}$
    \ENDIF
\ENDFOR
\IF{no valid recovery trajectory was collected}
    \STATE \textbf{return} $\pi_{\theta_{\mathrm{old}}}$ without an update
\ENDIF
\STATE For each sampled group, retain valid trajectories satisfying
$\mathcal{T}(\tau)\neq\varnothing$
\STATE Compute $A_{\mathcal{G}}(\tau)$ for each group
using Eq.~\eqref{eq:group_advantage}
\STATE Form $\mathbb{G}_{\mathsf{cl}}$, $\mathbb{G}_{\mathsf{rec}}$ by
excluding groups whose advantages are all zero, and construct $\mathcal{Z}$
\IF{$\mathcal{Z}=\varnothing$}
    \STATE \textbf{return} $\pi_{\theta_{\mathrm{old}}}$ without an update
\ENDIF
\STATE Perform one GRPO policy update using
Eq.~\eqref{eq:group_channel_weighting}
\STATE \textbf{return} $\pi_\theta$
\end{algorithmic}
\end{algorithm}
\section{Experiments}
\label{sec:experiments}

\subsection{Experimental Setup}
\label{sec:experimental_setup}

\begin{table*}[t]
\centering
\renewcommand{\arraystretch}{1.08}
\setlength{\tabcolsep}{2.5pt}
\fontsize{9}{10}\selectfont
\begin{tabular*}{0.94\textwidth}{@{\extracolsep{\fill}}lccccccccc@{}}
\toprule
\multirow{2}{*}{\textbf{Model}} &
\multirow{2}{*}{\makecell{\textbf{Stable}\\\textbf{ToolBench} \(\uparrow\)}} &
\multicolumn{3}{c}{\textbf{ToolMaze}} &
\multicolumn{2}{c}{\textbf{RobustBench-TC}} &
\multirow{2}{*}{\makecell{\textbf{MTU}\\\textbf{Bench} \(\uparrow\)}} &
\multirow{2}{*}{\makecell{\textbf{BFCL}\\\textbf{v4} \(\uparrow\)}} &
\multirow{2}{*}{\textbf{Avg.} \(\uparrow\)} \\
\cmidrule(lr){3-5}\cmidrule(lr){6-7}
& & \textbf{TSR} \(\uparrow\) & \textbf{PRR} \(\uparrow\) &
\textbf{RC} \(\downarrow\) & \textbf{Clean} \(\uparrow\) &
\makecell{\textbf{Pert.}\\\textbf{Overall}} \(\uparrow\) & & & \\
\midrule
\qwenm          & 56.4 & 28.8 & 33.7 & 68.1 & 74.8 & 60.4 & 58.3 & 62.9 & 53.4 \\
\qwenl          & 52.2 & 28.6 & 33.7 & 68.5 & 72.3 & 57.2 & 60.4 & 59.7 & 51.6 \\
\qwenagent      & 53.9 & 21.3 & 32.5 & 49.4 & 72.3 & 55.2 & 59.1 & 33.8 & 44.7 \\
\gpt            & 58.2 & 29.1 & 43.8 & 60.1 & 69.2 & 52.5 & 53.9 & 63.2 & 51.4 \\
\qwenxl         & 55.1 & 28.7 & 32.7 & 69.1 & 74.2 & 57.9 & 58.8 & 61.1 & 52.3 \\
\minimax        & 53.3 & 27.5 & 31.9 & 69.4 & 67.9 & 53.1 & 50.1 & 73.6 & 51.5 \\
\glm            & 62.6 & 38.4 & 44.3 & 59.3 & 74.8 & 58.4 & 66.0 & 69.9 & 59.1 \\
\deepseekflash  & 55.0 & 39.1 & 42.9 & 60.7 & 74.2 & 57.4 & 57.9 & 49.2 & 51.7 \\
\deepseek       & 58.6 & 39.3 & 45.2 & 58.4 & 72.3 & 54.2 & 59.0 & 52.1 & 52.6 \\
\midrule
\qwenxxs            & 27.8 & 10.2 & 18.6 & 81.5 & 61.0 & 44.2 & 26.0 & 27.1 & 27.1 \\
\quad + GRPO & 39.5 & 12.1 & 19.2 & 81.7 & 62.9 & 46.8 & 25.2 & \textbf{30.5} & 30.8 \\
\quad + \sys       & \textbf{41.9} & \textbf{15.9} & \textbf{27.6} & \textbf{77.6} & \textbf{66.0} & \textbf{47.8} & \textbf{27.2} & 27.9 & \textbf{32.1} \\
\midrule
\qwenxs            & 54.1 & 23.6 & 28.4 & 73.3 & 71.7 & 55.8 & 60.3 & 54.4 & 49.6 \\
\quad + GRPO & 56.4 & 19.6 & 24.1 & 76.2 & 70.4 & 54.8 & 59.5 & 54.9 & 49.0 \\
\quad + \sys       & \textbf{61.3} & \textbf{25.9} & \textbf{30.5} & \textbf{71.5} & \textbf{72.3} & \textbf{55.8} & \textbf{61.8} & \textbf{57.0} & \textbf{52.3} \\
\midrule
\qwens             & 57.3 & 27.1 & 30.3 & 70.9 & 77.4 & 59.7 & 49.8 & 53.9 & 49.6 \\
\quad + GRPO & 63.2 & 22.6 & 27.0 & 74.2 & 79.2 & 60.6 & 51.6 & 52.0 & 50.0 \\
\quad + \sys       & \textbf{66.5} & \textbf{27.2} & \textbf{31.7} & \textbf{70.5} & \textbf{79.2} & \textbf{61.4} & \textbf{52.4} & \textbf{54.6} & \textbf{52.4} \\
\bottomrule
\end{tabular*}
\caption{In-domain tool-use performance (\%).
Arrows indicate the preferred direction.
ToolMaze reports TSR, PRR, and RC, each macro-averaged over C1--C4 within a perturbation mode and then averaged over P1--P4.
Avg.\ is the unweighted mean of one primary performance metric from each benchmark: StableToolBench, ToolMaze TSR, RobustBench-TC Perturbed Overall, MTU-Bench, and BFCL-v4.
ToolMaze PRR and RC, together with RobustBench-TC Clean, are reported separately.}
\label{tab:main}
\end{table*}

\noindent \textbf{Training data.}
We construct the training set of 4,966 source queries from normalized ToolBench training queries and their query-specific tool schemas~\citep{qin2024toolllm}, and collect rollouts in a StableToolBench-based tool environment~\citep{guo-etal-2024-stabletoolbench}.
The retained query texts have no exact overlap with the StableToolBench evaluation queries.
Clean and recovery trajectories are generated on policy during training rather than drawn from an offline trajectory dataset.

\noindent \textbf{Evaluation benchmarks.}
We evaluate in-domain tool-use performance on five benchmarks with complementary scopes.
StableToolBench \citep{guo-etal-2024-stabletoolbench} evaluates multi-step API use in a stable virtual tool environment; ToolMaze \citep{zhu2026tools} evaluates task completion and recovery under explicit or implicit, transient or persistent tool perturbations; and the evaluated static subset of RobustBench-TC \citep{zhou2026simulation} measures function-calling accuracy under observation, action-space, and reward perturbations.
MTU-Bench \citep{wang2024mtubench} evaluates single- and multi-turn interaction with one or multiple tools, while BFCL-v4 \citep{yan2025bfcl} evaluates executable function calling across five settings.
ToolMaze and RobustBench-TC directly test behavior under tool-side perturbations, whereas StableToolBench, MTU-Bench, and BFCL-v4 primarily measure general tool-use performance.
For ToolMaze, task success rate (TSR) measures overall task completion, perturbation recovery rate (PRR) measures recovery conditioned on perturbation exposure, and recovery cost (RC) measures the additional interaction cost of recovery.
Higher TSR and PRR indicate better performance, whereas lower RC indicates more efficient recovery.
For each metric, we first macro-average over C1--C4 within each of P1--P4 and then average over the four perturbation modes.
For general capability retention, we report seven out-of-domain benchmarks spanning science, medicine, mathematics, and logic.
The science benchmarks are BioProBench-PQA \citep{liu2025bioprobench} and SciCUEval \citep{yu2026scicueval}; the medical benchmark is MedGUIDE \citep{li2025medguide}; the mathematical benchmarks are MMLU-Math \citep{hendrycks2021measuring}, SVAMP \citep{patel-etal-2021-nlp}, and MATH-500, a 500-problem subset of MATH \citep{hendrycks2021measuring2}; and the logic benchmark is FOLIO \citep{han-etal-2024-folio}.
These OOD benchmarks are used only for evaluation and do not contribute training data.

\noindent \textbf{Models and baselines.}
We post-train Qwen3.5 models at three scales: \qwenxxs, \qwenxs, and \qwens~\citep{qwen35}.
For same-backbone comparisons, we include the original Base model and GRPO, which is trained exclusively on clean trajectories using the same number of rollouts per query as \sys~\citep{shao2024deepseekmath}.
We additionally evaluate larger frontier models: \qwenm{}, \qwenl{}, \qwenxl{}~\citep{qwen35}, \qwenagent{}~\citep{zuo2026qwen},\gpt{}~\citep{openai2025gptoss}, \minimax{}~\citep{minimax2026m2}, \glm{}~\citep{zai2026glm52}, \deepseekflash{}, and \deepseek{}~\citep{deepseekai2026deepseekv4}.
These external models receive no task-specific training and are evaluated under the same benchmark protocols.

\noindent \textbf{Training details.}
All post-training runs use two epochs, a global query batch size of 64, a learning rate of \(1\times10^{-6}\), and seed 42.
For each query, \sys samples four clean trajectories and, when an eligible interruption subtype--step pair can be selected, eight recovery suffixes from one shared interrupted history; GRPO samples 12 clean trajectories.
Rollouts use a temperature of 0.8 and top-\(p\) of 0.95.
Thinking is disabled in all training and evaluation runs.
We use the corresponding Base model as the frozen reference policy, with the low-variance KL estimator and a KL coefficient of \(10^{-3}\).
The clean and recovery channels are combined before any policy update and use the same task reward.
Training is conducted on eight NVIDIA H200 GPUs.

\subsection{Main Results}
\label{sec:main_results}

Table~\ref{tab:main} compares \sys with Base and GRPO at three backbone scales, together with nine larger external models, across the five in-domain benchmarks.
In addition to overall task success, the ToolMaze columns report PRR and RC to measure conditional recovery success and recovery cost.

\noindent \textbf{\sys outperforms Base and GRPO in Avg.\ at every scale.}
\sys reaches 32.1, 52.3, and 52.4 at 0.8B, 4B, and 9B, respectively, and exceeds both same-backbone baselines at every scale.
Relative to Base, \sys scores higher in 14 of the 15 combinations of benchmarks and model scales and ties one; relative to GRPO, it scores higher in 14.

\noindent \textbf{\sys improves recovery while maintaining or improving performance under both clean and perturbed conditions.}
On ToolMaze, \sys improves PRR and reduces RC relative to both Base and GRPO at all three scales.
On RobustBench-TC, it raises clean accuracy over Base at all three scales; perturbed overall accuracy increases from 44.2 to 47.8 at 0.8B and from 59.7 to 61.4 at 9B, while matching Base after rounding at 4B.

\noindent \textbf{\sys-trained compact agents are competitive with several substantially larger models.}
The 4B and 9B \sys agents achieve Avg.\ scores of 52.3 and 52.4, respectively, each matching or exceeding six of the nine larger external models.
Because these models receive no task-specific training and differ in architecture and scale, this is a descriptive reference rather than a controlled comparison of model scale.

\FloatBarrier
\subsection{Ablation Studies}
\label{sec:ablation_studies}

\begin{figure}[t]
\centering
\includegraphics[width=\columnwidth]{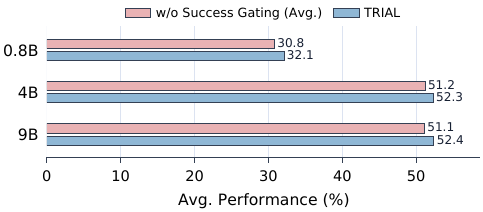}
\caption{
Ablation: w/o Success Gating.
The \emph{w/o Success Gating} variant removes the success requirement from
intervention selection.
}
\label{fig:clean_success_gating}
\end{figure}

We first compare \sys with \emph{w/o Success Gating}, which removes only the success requirement from intervention selection.
Figure~\ref{fig:clean_success_gating} compares their Avg.\ at each backbone scale.

\noindent \textbf{Success-gated intervention selection improves Avg.\ at all three model scales.}
It raises Avg.\ by 1.4, 1.1, and 1.3 percentage points at 0.8B, 4B, and 9B, respectively.
These consistent gains suggest that success gating provides a cleaner basis for recovery learning, since the underlying trajectory is known to solve the task without interruption.
This reduces the influence of failures unrelated to the injected interruption.

\begin{figure}[t]
\centering
\includegraphics[width=\columnwidth]{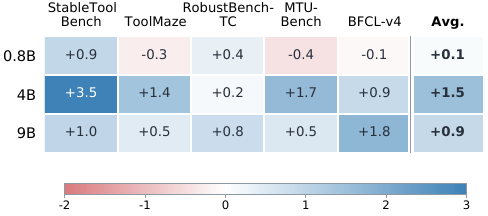}
\caption{
Ablation: w/o Shared-History Recovery Sampling.
Each cell reports \sys minus \emph{w/o Shared-History Recovery Sampling} in
percentage points; positive values favor \sys.
The variant constructs a separate interrupted history for each
recovery suffix.
}
\label{fig:matched_intervention_ablation}
\end{figure}

We next compare \sys with \emph{w/o Shared-History Recovery Sampling}.
This variant independently constructs an interrupted history for each recovery suffix.
It therefore removes only the within-group shared-history constraint.
Figure~\ref{fig:matched_intervention_ablation} reports the performance difference between \sys and this ablation for each benchmark and model scale.

\noindent \textbf{Shared-history recovery sampling shows larger observed gains at 4B and 9B.}
Using one shared interrupted history improves Avg.\ by 1.5 points at 4B and 0.9 points at 9B, with positive changes on all five benchmarks at both scales.
At 0.8B, the positive and negative benchmark-level changes largely offset, yielding a 0.1-point Avg.\ gain.
These results suggest that sharing the same agent-visible interrupted history provides a more controlled basis for group-relative optimization, reducing variation in recovery context across sampled suffixes.

\subsection{General Capability Retention}
\label{sec:capability_retention}

\begin{table}[t]
\centering
\renewcommand{\arraystretch}{1.06}
\setlength{\tabcolsep}{2.5pt}
\fontsize{9}{10}\selectfont
\begin{tabular*}{\columnwidth}{@{\extracolsep{\fill}}lcccc@{}}
\toprule
\multirow{2}{*}{\textbf{Benchmark}} &
\multicolumn{2}{c}{\textbf{\qwenxs}} &
\multicolumn{2}{c}{\textbf{\qwens}} \\
\cmidrule(lr){2-3}\cmidrule(lr){4-5}
& \textbf{Base} & \textbf{+\sys} & \textbf{Base} & \textbf{+\sys} \\
\midrule
BioProBench-PQA & 25.3 & 25.7 & 23.7 & 24.0 \\
SciCUEval       & 36.1 & 36.6 & 35.5 & 35.5 \\
\addlinespace[1pt]
MedGUIDE        & 28.3 & 29.1 & 13.5 & 13.4 \\
\addlinespace[1pt]
MMLU-Math       & 86.7 & 87.1 & 87.2 & 87.8 \\
SVAMP           & 91.0 & 92.0 & 92.7 & 93.7 \\
MATH-500        & 58.8 & 59.4 & 61.4 & 61.4 \\
\addlinespace[1pt]
FOLIO           & 70.1 & 71.1 & 73.0 & 75.0 \\
\midrule
\textbf{Avg.}         & 56.6 & 57.3 &
55.3 & 55.8 \\
\bottomrule
\end{tabular*}
\caption{General capability retention on seven out-of-domain benchmarks.
}
\label{tab:ood_generalization_4b9b}
\end{table}

To assess whether joint training on clean and recovery trajectories preserves capabilities beyond the training tasks, Table~\ref{tab:ood_generalization_4b9b} compares Base and \sys at 4B and 9B on 7 benchmarks spanning science, medicine, mathematics, and logic. 

\noindent \textbf{\sys retains general-task performance at both model scales.}
Across these benchmarks, Avg.\ rises from 56.6 to 57.3 at 4B, with improvements on every task.
At 9B, Avg.\ changes from 55.3 to 55.8: \sys improves four tasks, matches two, and decreases by only 0.1 points on MedGUIDE.

\subsection{Error Analysis}
\label{sec:error_analysis}

\begin{figure}[t]
\centering
\includegraphics[width=\columnwidth]{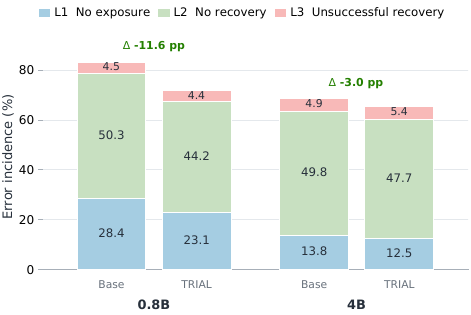}
\caption{
Error-category incidence on ToolMaze P1--P4.
Each bar reports the percentage of the corresponding error category.
Task successes and failures occurring only after successful recovery are not
L1--L3 errors, so stacks
need not sum to 100\%.
Modes are assigned by the Qwen-AgentWorld-35B-A3B judge.
}
\label{fig:recovery_failure_modes}
\end{figure}

\noindent\textbf{Error categories.}
For each failed ToolMaze trajectory, a model judge assigns one of three mutually exclusive categories from observable events:
\textbf{L1: Failure without interruption exposure}, where the task fails before exposure or never reaches the interruption;
\textbf{L2: No recovery}, where the interruption is observed but the agent makes neither a recovery-directed adaptation nor at least two unchanged post-exposure retries; and
\textbf{L3: Unsuccessful recovery}, where such behavior occurs but fails to restore the required information or state.
Recovery-directed adaptations include changed retries, alternative tools, reconstruction, clarification, and replanning.
Failures occurring only after all encountered interruptions are resolved are excluded from L1--L3.
Figure~\ref{fig:recovery_failure_modes} compares the incidence of L1--L3 between Base and \sys at 0.8B and 4B on ToolMaze P1--P4.

\noindent \textbf{\sys primarily reduces failures before a recovery attempt is made.}
The combined L1--L3 incidence falls from 83.3\% to 71.7\% at 0.8B and from 68.5\% to 65.5\% at 4B.
The reductions are concentrated in L1 and L2, whose combined incidence decreases by 11.4 and 3.4 percentage points, respectively, whereas L3 changes by only \(-0.2\) and \(+0.5\) points.
Thus, the overall reductions mainly reflect fewer failures before exposure and fewer exposed cases without a recovery-directed response, rather than consistently fewer unsuccessful recovery attempts.
This model-judged comparison uses independently selected repeats from the fixed ToolMaze P1--P4 set and is descriptive rather than causal.

\subsection{Trade-offs}
\label{sec:tradeoffs}

\begin{figure}[t]
\centering
\includegraphics[width=\columnwidth]{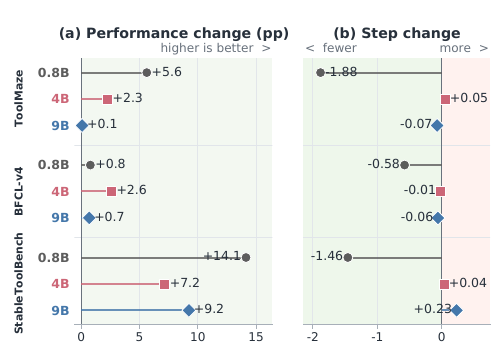}
\caption{
Performance and interaction-step changes.
Each row reports \sys minus Base for one benchmark and backbone size; positive performance change and negative step change are preferred.
}
\label{fig:performance_interaction_efficiency_dual_delta}
\end{figure}

Figure~\ref{fig:performance_interaction_efficiency_dual_delta} descriptively compares the changes from Base to \sys in performance and interaction steps within each benchmark.
Positive values are preferred in the performance panel, whereas negative values are preferred in the step panel.

\noindent \textbf{\sys improves performance without systematically increasing interaction step.}
Across the nine reported settings, performance improves in every case, while interaction steps decrease in six and increase by no more than 0.23 in the remaining three.
In the three settings with more interaction steps, performance still rises by 2.3--9.2 points; the largest performance gain (+14.1 points) instead coincides with 1.46 fewer steps.
This pattern suggests that the performance gains are not primarily driven by longer tool-use trajectories.
\section{Conclusion}
\label{sec:conclusion}

In this work, we formalize recovery from a single, transient tool-response interruption following a valid tool call and introduce an operational taxonomy spanning runtime execution, response integrity, and content consistency.
Building on this taxonomy, we propose \sys, an interruption-aware RL framework that constructs controlled recovery rollouts from successful clean trajectories and jointly optimizes clean trajectories and post-interruption recovery suffixes.
Across three model scales and five in-domain benchmarks, \sys achieves higher average performance than the corresponding Base and GRPO baselines at every scale.
In the recovery-focused evaluation, it also achieves a higher perturbation recovery rate and lower recovery cost than both baselines.
The 4B and 9B models retain general-task performance across seven out-of-domain benchmarks.
Together, these results indicate that controlled interruption training can improve recovery under the evaluated perturbations while preserving general tool-use performance.

\section*{Acknowledgments}
We thank the anonymous reviewers and the area chair for their valuable feedback throughout the review process.
This work is supported in part by the National Natural Science Foundation of China (Grant~625B2131), in part by the National Key R\&D Program of China (Grant~2023YFC3806000), in part by the National Natural Science Foundation of China (Grants~62676280 and~62406226), in part by the Shanghai Sailing Program (Grant~24YF2748700), in part by New-Generation Information Technology under the Shanghai Key Technology R\&D Program (Grant~25511103500), and in part by Shanghai Artificial Intelligence Laboratory.

\bibliography{aaai2027}

\end{document}